\documentclass[sigconf,pbalance]{acmart}
\setcopyright{none}
\acmConference[Kaggle Competition]{Filament Segmentation Challenge}{2026}{\href{https://www.kaggle.com/competitions/filament-segmentation-2026}{kaggle.com/competitions/filament-segmentation-2026}}
\acmBooktitle{Competition Report}
\acmDOI{}
\acmISBN{}

\usepackage{xcolor}

\usepackage{mathtools}

\usepackage{subcaption}

\usepackage{tabularx}
\usepackage{multirow}

\ifdefined\placeholders
  \newsavebox{\phbox}
  \newcommand{\figbox}[2]{\savebox{\phbox}{#2}\fbox{\parbox[c][\dimexpr\ht\phbox+\dp\phbox-2\fboxsep-2\fboxrule\relax][c]{\dimexpr\wd\phbox-2\fboxsep-2\fboxrule\relax}{\centering\small\textsf{[#1]}}}}
\else
  \newcommand{\figbox}[2]{#2}
\fi
\usepackage{tikz}
\usetikzlibrary{arrows.meta,backgrounds,fit,positioning}

\begin{document}

\title[A Calibrated Three-Family Ensemble with Crop Refinement for Solar Filaments]{Beyond Annotator Agreement: A Calibrated Three-Family Ensemble with Crop Refinement for Solar Filaments}
\subtitle{Third-Place Solution to the Solar Filament Segmentation Challenge 2026}

\author{Vedran Hrabar}
\affiliation{
  \institution{Faculty of Electrical Engineering and Computing, University of Zagreb}
  \city{Zagreb}
  \country{Croatia}
}
\email{vedran.hrabar@fer.unizg.hr}

\begin{abstract}
    This report describes the third-place solution to the Solar Filament Segmentation Challenge~2026, an IEEE BigData Cup competition on automatic segmentation of solar filaments in GONG H-alpha observations.
    On the training labels, one annotator scored against another reaches a Panoptic Quality (PQ) of only 0.34.
    Post-processing is calibrated on pooled out-of-fold maps, apart from one cut set by leaderboard probes, and each change is compared against a matching control.
    In the \texttt{final} variant, four networks from three encoder families (ResNet34, MiT-B2 and HRNet-W32, the last also at twice the input resolution) produce a probability map.
    A crop refiner then redraws and scores every proposal, and barbs are grown from the observation without labels.
    The variant reaches an out-of-fold PQ of 0.4668 over 1154 annotation records and 0.40 on the public leaderboard.
    Four released variants span 0.4508 to 0.4668 PQ at 1.2 to 10.8~s per observation.
\end{abstract}


\maketitle

% ==================================== %
%              INTRODUCTION            %
% ==================================== %
\section{Introduction}\label{sec:introduction}
    This report goes over the details of our submitted solution to the Solar Filament Segmentation Challenge~2026~\cite{filament-segmentation-2026}.
    The challenge, launched on July~10,~2026, is organized by the Earth-Space AI Research (ESAIR) Lab\footnote{\href{https://www.esairlab.com/home}{www.esairlab.com/}}.
    This challenge utilizes the MAGFiLO dataset for evaluation of the segmentation algorithms~\cite{ahmadzadeh2024dataset}.

    The solution~\cite{hrabar_2026_24236505}\footnote{Code and weights: \url{https://github.com/vhrabar/solfire}} makes four contributions.
    An ensemble of three encoder families is trained on annotator-averaged targets.
    A crop refiner redraws each proposal and predicts the IoU it will earn, raising out-of-fold PQ from 0.4594 to 0.4637 on the 15-model ensemble (Table~\ref{tab:progression}).
    Barbs are grown from the image without labels.
    A validation protocol with pooled and nested scores separates real gains from seed noise, and the rejected changes are reported in Section~\ref{sec:negative}.

% ==================================== %
%      DATA AND VALIDATION PROTOCOL    %
% ==================================== %
\section{Data and Validation Protocol}\label{sec:data}
    The training set contains 707 observations and 1154 annotation records (411 observations with one annotator, 145 with two, 151 with three).
    Together, these records hold 8199 filament polygons with a median area of 1228 px.
    Thin structures under about 5 px make up 1.9\% of the annotated area.
    One annotator's set was scored against another's on the 296 observations with several records.
    This comparison gives PQ~0.34 (SQ 0.634, RQ 0.54), and only 40\% of one annotator's thin pixels fall inside another annotator's mask.
    Scored on the same 296 observations, the final model reaches 0.468 out of fold (0.470 at the shipped cuts).
    Record by record, the model scores higher against a record than the other annotators of that observation do on 82\% of the 743 records (median gain 0.12).

    PQ~\cite{kirillov2019panoptic} matches a prediction to a filament at IoU~$>0.5$ and computes $\mathrm{PQ}=\sum_{\mathrm{TP}}\mathrm{IoU}\,/\,(|\mathrm{TP}|+\tfrac12|\mathrm{FP}|+\tfrac12|\mathrm{FN}|)$.
    Ground-truth instances are the individual polygons rasterised as COCO RLE~\cite{lin2014coco}, and each record is scored separately.

    The five folds are grouped by observation and not separated in time.
    The median out-of-fold observation lies 2.0 days from a training one and the median test observation 1.5 days, so neither score covers unseen periods.
    The score is out-of-fold (OOF) PQ, with TP, FP, FN and IoU pooled over all 1154 records as the evaluator does.
    A \emph{nested} score is also reported, with parameters chosen on four folds and applied to the fifth.
    Rerun noise is about 0.0006 on average for the three-family ensemble (from four comparisons that should have no effect) and 0.007 at most (one single-family five-model set), and $\pm0.001$ for the refiner.
    A change is therefore compared with a control on the same seed and folds, and adopted only if it beats that control by $>0.002$ after the full pipeline, with the nested score agreeing.

% ==================================== %
%              METHODOLOGY             %
% ==================================== %
\section{Methodology}\label{sec:methodology}
\begin{figure*}[t]
        \centering
        \includegraphics[width=\textwidth,trim=4pt 4pt 4pt 4pt,clip]{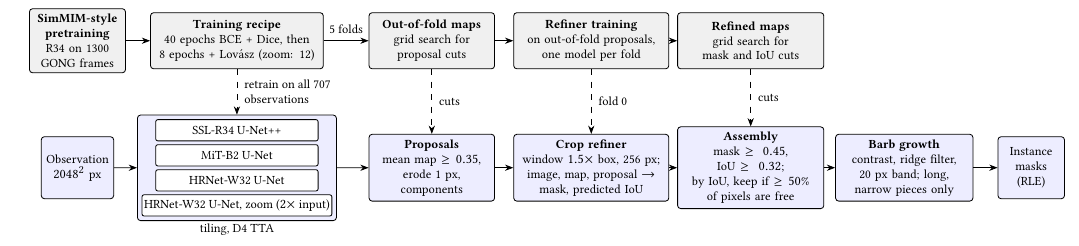}
        \caption{Pipeline of the \texttt{final} variant.
        Dashed arrows carry training outputs into inference.}\label{fig:pipeline}
        \Description{Flow diagram of the final variant.
        The inference row runs left to right: a 2048 by 2048 pixel observation enters four segmentation networks, which form the ensemble; proposals are cut from the mean map, redrawn and scored by the crop refiner, assembled into instances, extended by barb growth, and written as instance masks.
        A training row above it covers SimMIM-style pretraining, the training recipe, out-of-fold maps, refiner training and refined maps, and dashed arrows carry the retrained models, the refiner of fold 0 and the calibrated cuts down into inference.}
    \end{figure*}

    Figure~\ref{fig:pipeline} shows the pipeline of the \texttt{final} variant\footnote{Kaggle notebook: \url{https://www.kaggle.com/code/vhrabar/solfire-final-pipeline}.}.

    \subsection{Preprocessing and Targets}\label{subsec:preprocessing}
    Each $2048\times2048$ JPEG observation is read as one greyscale channel in $[0,1]$ and standardised with the ImageNet~\cite{deng2009imagenet} statistics used in encoder pretraining (mean 0.449, standard deviation 0.226 for one grey channel).
    No contrast enhancement is applied (Section~\ref{sec:negative}).

    Polygons are rasterised with pycocotools, as in the evaluator, and those of one annotation record are merged into a binary mask.
    The target of an observation is the mean of its record masks, the fraction of annotators who marked each pixel.
    Observations therefore carry equal weight in training, however many records they have.

    \subsection{Models}\label{subsec:models}
    The \texttt{final} variant averages four networks\footnote{The same weights as a Kaggle model: \url{https://www.kaggle.com/models/vhrabar/filament-segmentation-2026}.} from three encoder families, all built with Segmentation Models PyTorch~\cite{iakubovskii2019smp}.
    The three families are a U-Net++~\cite{zhou2018unetpp} with a ResNet34 encoder~\cite{he2016resnet}, a U-Net~\cite{ronneberger2015unet} with the MiT-B2 encoder of SegFormer~\cite{xie2021segformer}, and a U-Net with an HRNet-W32 encoder~\cite{wang2021hrnet}.
    A second HRNet-W32 U-Net, the zoom member, reads the observation at twice its resolution.
    Encoders start from ImageNet weights, with the first convolution reduced to one input channel.
    The four networks hold 125.5\,M parameters (26.1, 27.5, 36.0 and 36.0\,M).

    \textbf{SimMIM-style pretraining.} In \texttt{final} and \texttt{fast}, the ResNet34 U-Net++ is first pretrained in the style of SimMIM~\cite{xie2022simmim} on 1300 unlabelled GONG~\cite{harvey1996gong} H-alpha frames from 2023--2025, which do not overlap the 2011--2022 MAGFiLO observations.
    The frames are raw FITS from the NSO archive\footnote{\url{https://gong2.nso.edu/HA/haf}}, converted to JPEG with the MLEcoFi FITS2JPEG converter\footnote{\url{https://bitbucket.org/dataresearchlab/mleco-fits2jpegconvertor}} of the MAGFiLO authors' group, and kept only in bursts of five that pass brightness and dark-patch checks.
    They are published as~\cite{vedran_hrabar_2026}.
    In each $512\times512$ crop, 60\% of the $32\times32$ patches are replaced by the crop mean, and the whole network learns to reconstruct them with an L1 loss on per-patch normalised targets, as in MAE~\cite{he2022mae}.
    Unlike SimMIM, the network is convolutional and hidden patches take the crop mean instead of a learned token.
    After 30 epochs, the output layer is dropped and the rest initialises supervised training.

    \subsection{Training}\label{subsec:training}
    An epoch draws seven $512\times512$ crops per observation at native resolution.
    With probability 0.7, a crop contains a random vertex of a random filament polygon at a random position, and otherwise it is placed uniformly.
    Augmentation consists of flips, quarter turns, and gamma, brightness and contrast jitter.

    Models train for 40 epochs on an equally weighted sum of BCE (positive weight 5) and a soft Dice loss~\cite{milletari2016vnet}.
    AdamW~\cite{loshchilov2019adamw} is used with batch size 8, weight decay 0.01, and a peak learning rate of $4\times10^{-4}$ ($0.25\times$ on the encoder), with three warm-up epochs and cosine decay.

    A fine-tune stage of 8 epochs at $10^{-4}$ then adds a Lovász hinge~\cite{berman2018lovasz} of weight 0.5, computed on soft targets binarised at 0.5.
    The zoom member instead starts from the base HRNet and trains for 12 epochs at $2\times$ input.

    The shipped models repeat both stages on all 707 observations and keep the final epoch, as nothing is held out for selection.
    A control over the fine-tune stage supports this.
    On OOF, the final epoch scores 0.4602 and the validation-selected epoch 0.4593.

    \subsection{Inference}\label{subsec:inference}
    \textbf{Tiling.}
    Models run on $512\times512$ windows of the full observation, the crop size of training.
    The last window of each row and column is moved back to the image border to avoid padding.
    Overlapping windows are blended with separable raised-cosine weights with a floor of 0.05 at the border.
    Windows with no pixel above $10/255$ lie off the disk.
    Their probability is set to zero and the model is not run on them, to save time.

    \textbf{Test-time augmentation.}
    The \texttt{final} variant averages all eight views of the dihedral group D4.
    It does so in two passes per model, the four flips at 50\% window overlap and the four flips of the quarter-turned image at 25\%.
    Other variants use the four flips at 25\% overlap.

    \textbf{Zoom member.}
    The zoom member sees the observation upsampled bilinearly by $2\times$, giving a thin filament more pixels.
    Tiling is the same, and the output map is downsampled back to native resolution.
    Member probability maps are averaged with equal weights.
    All models run in fp16 under autocast.

    \subsection{Post-processing and Calibration}\label{subsec:calibration}
    The ensemble map is thresholded, grown or shrunk by a signed number of 4-connected steps, and split into 8-connected components.
    Components are scored by their mean probability, and those below a minimum score or area are dropped.
    A low threshold keeps a filament in one piece, and the score cut then removes uncertain ones, since under PQ a false positive costs as much as a miss.
    The four parameters are chosen jointly for each variant by grid search on its pooled OOF maps.
    The grid holds 9 thresholds from 0.25 to 0.65 (finest, in steps of 0.025, between 0.3 and 0.4), offsets from $-2$ to $+1$, minimum areas of 0, 128, 256 and 512\,px, and 13 minimum scores from 0 to 0.94 (finest, in steps of 0.025, between 0.6 and 0.75), 1872 settings in all.
    Components are labelled once per threshold and offset, as the area and score cuts only remove them.

    Every variant settles on one step of erosion, no area cut, a threshold of 0.35 or 0.375, and a minimum score of 0.65 or 0.675.
    In \texttt{tiny} this is the output.
    In the other variants, the threshold and offset only cut the proposals, and the refiner sets its own cuts (Section~\ref{subsec:refiner}).

    \subsection{Crop Refiner}\label{subsec:refiner}
    \textbf{Proposals.}
    Components of at least 32\,px in the thresholded, eroded map become proposals, with no score cut at this point.
    A square window centred on the proposal's box, with a side of $1.5\times$ the longer box side (at least 128\,px), is cut out and resized to $256\times256$, to show one filament at full resolution with its surroundings.

    \textbf{Refiner network.}
    A ResNet34 U-Net (24.4\,M parameters, ImageNet weights) reads the observation, the ensemble map and the binary proposal as three channels.
    It redraws the mask of that one filament, and a head on the bottleneck predicts the IoU the mask will earn.

    \textbf{Refiner training.}
    Samples are the components of the variant's pooled OOF maps at thresholds 0.3, 0.375 and 0.45.
    They resemble the proposals seen at test time.
    A proposal within IoU 0.85 of one already taken is skipped, leaving 18{,}840 samples for \texttt{final}.
    In each annotation record, the target is the filament that overlaps the proposal best.
    The mask loss is BCE plus soft Dice against the mean of these filaments over the records.
    The IoU head adds a BCE term of weight 0.5.
    Its target is the earned score, the IoU of the mask cut at 0.5 with each record's filament (zero if it does not exceed 0.5), averaged over the records.
    Training runs for 12 epochs with AdamW (batch size 32, peak learning rate $3\times10^{-4}$, $0.5\times$ on the encoder, one warm-up epoch, cosine decay).
    Augmentation is flips, transposes, and gamma and gain jitter on the observation channel.

    A fold's refiner trains only on the other folds, and OOF scores use the refiner that did not see the observation.
    Released variants ship the refiner of fold 0.
    I did not train a refiner on all five folds.
    Averaging the five fold refiners did not help (their masks match the single one at foreground IoU 0.97), the expected gain is below the $\pm0.001$ seed noise, and no held-out data could score it.

    \textbf{Assembly.}
    Masks and predicted IoUs are averaged over the original window and its two flips, and each mask is resized back to native resolution, cut, and reduced to its largest component.
    Instances are painted in order of predicted IoU, and only onto free pixels.
    An instance is dropped if its predicted IoU is below the cut or less than half of its pixels are free, because two fragments of one filament are both redrawn as the whole filament.

    Mask and IoU cuts are grid-searched on the refined OOF instances (7 mask cuts in $[0.3, 0.6]$ and 31 IoU cuts in $[0, 0.6]$).
    Shipped pairs are 0.45 and 0.32 for \texttt{final}, 0.5 and 0.32 for \texttt{fast}, and 0.45 and 0.28 for \texttt{lite}.
    For \texttt{final}, the IoU cut is stricter than its OOF best of 0.28 because of leaderboard probes (Section~\ref{subsec:progression}).
    On the \texttt{final} ensemble the refiner reaches 0.4700 at its best cuts, against 0.4611 for the same proposals scored by mean probability, a gain of 0.0089.
    The smaller gain of 0.0043 in Table~\ref{tab:progression} was measured when the refiner was first added, on the 15-model ensemble.
    Using the predicted IoU alone on the unrefined masks gives 0.4632, so most of the gain comes from the redrawn masks.

    \subsection{Barb Growth}\label{subsec:barbs}
    Barbs are mostly unlabelled in the annotations, and a dedicated head failed to learn them (Section~\ref{sec:negative}), so every variant grows them from the observation as its last step, without labels.
    The contrast of a pixel is $(B-I)/B$, where $I$ is the observation and $B$ a median over about 60\,px, smoothed with a Gaussian of $\sigma=1$.
    In a 20\,px band around each instance, a pixel is a candidate if its contrast exceeds 0.05 and a Sato ridge filter~\cite{sato1998line} with $\sigma\in\{1,2\}$ exceeds 0.025.

    Only the 8-connected candidate pieces that touch the instance are considered.
    The length of a piece is the distance from its point nearest the instance to its farthest point, and its mean width is its area over this length.
    A piece is kept if its length is at least four times its mean width and that width is at most 4\,px.
    Kept pixels only fill background and never take pixels from another instance.

    PQ cannot select these settings, because every contrast and ridge cut tried lowers it, by 0.0006 to 0.047 before the shape filter.
    As shipped, it adds 49{,}000 pixels over the OOF observations and moves \texttt{final} from 0.4692 to 0.4668.
    I keep it because the organisers want barbs in the masks.

% ==================================== %
%              EVALUATION              %
% ==================================== %
\section{Evaluation}\label{sec:evaluation}
    \subsection{Released Variants}\label{subsec:variants}
    The figures in Table~\ref{tab:presets} come from the five-fold system, not from the shipped models (Section~\ref{sec:limitations}).
    All variants ship with barbs enabled at a cost of about 0.002 PQ\@.
    Nested scores without barbs are 0.4655 for \texttt{fast} and 0.4628 for \texttt{lite}.
    For \texttt{final}, the nested score of 0.4691 was computed with the OOF-best cut (OOF 0.4700), while the shipped cut is stricter (OOF 0.4692).

    \begin{table*}[t]
        \caption{
            Released variants.
            OOF quality over the 1154 records, with barbs except the no-barbs PQ column.
            Time and peak VRAM over the 180 test observations on an NVIDIA GeForce RTX 5070~Ti.
            Dice is per record and over matched pairs.
            Errors: a filament (missed) or prediction (spurious) touching nothing, a filament (split) or prediction (merged) touching two or more.
            Missed and split are shares of annotated filaments, spurious and merged shares of predictions.
            Overlaps below the IoU match are in no column.
        }\label{tab:presets}
        \footnotesize
        \setlength{\tabcolsep}{2.4pt}
        \begin{tabular}{llllrrrrrrrrrrrrrr}
            \toprule
            & \multicolumn{3}{c}{Configuration} & \multicolumn{3}{c}{Cost} & & \multicolumn{2}{c}{PQ} & & & \multicolumn{2}{c}{Dice} & \multicolumn{4}{c}{Errors (\%)} \\
            \cmidrule(lr){2-4} \cmidrule(lr){5-7} \cmidrule(lr){9-10} \cmidrule(lr){13-14} \cmidrule(lr){15-18}
            Variant & Models & Refiner & TTA & \begin{tabular}[b]{@{}r@{}}Time\\(s/img)\end{tabular} & \begin{tabular}[b]{@{}r@{}}VRAM\\(GiB)\end{tabular} & \begin{tabular}[b]{@{}r@{}}Weights\\(MB)\end{tabular} & LB & barbs & no barbs & SQ & RQ & record & matched & missed & split & spurious & merged \\
            \midrule
            \texttt{final} & SSL-R34, MiT-B2, HRNet, zoom & yes & D4 & 10.8 & 4.0 & 303 & 0.40 & \textbf{0.4668} & 0.4692 & 0.689 & 0.678 & 0.662 & 0.813 & 24.3 & 2.1 & 11.6 & 2.1 \\
            \texttt{fast} & same 4 & yes & flips & 4.1 & 4.0 & 303 & 0.40 & \textbf{0.4642} & 0.4664 & 0.688 & 0.675 & 0.660 & 0.812 & 22.9 & 2.6 & 12.1 & 2.0 \\
            \texttt{lite} & R34, MiT-B2, HRNet & yes & flips & 2.0 & 3.9 & 230 & 0.39 & \textbf{0.4614} & 0.4637 & 0.687 & 0.672 & 0.668 & 0.811 & 21.7 & 2.6 & 13.1 & 2.1 \\
            \texttt{tiny} & HRNet & no & flips & 1.2 & 1.8 & 73 & 0.39 & \textbf{0.4508} & 0.4531 & 0.679 & 0.664 & 0.667 & 0.806 & 18.2 & 2.9 & 14.8 & 3.0 \\
            \bottomrule
        \end{tabular}
    \end{table*}

    PQ with barbs has 95\,\% percentile bootstrap intervals, resampling whole observations (2000 draws) because the records of one observation are not independent: \texttt{final} 0.4668 [0.4581, 0.4758], \texttt{fast} 0.4642 [0.4556, 0.4731], \texttt{lite} 0.4614 [0.4528, 0.4705] and \texttt{tiny} 0.4508 [0.4416, 0.4602].
    Paired, \texttt{final} beats \texttt{lite} by 0.0054 [0.0021, 0.0086] and \texttt{tiny} by 0.0160 [0.0115, 0.0207].
    The differences of \texttt{final} over \texttt{fast} (+0.0026 [$-$0.0005, 0.0056]) and of \texttt{fast} over \texttt{lite} (+0.0028 [$-$0.0003, 0.0059]) include zero, so the gains of D4 TTA and the zoom model cannot be separated from noise.
    The intervals cover evaluation-set sampling only, not the seed noise (about 0.0006, at most 0.007) of each single full-data training.

    \subsection{Qualitative Results}\label{subsec:qualitative}
\begin{figure}[t]
        \centering
        \figbox{Qualitative figure}{\includegraphics[width=0.82\columnwidth]{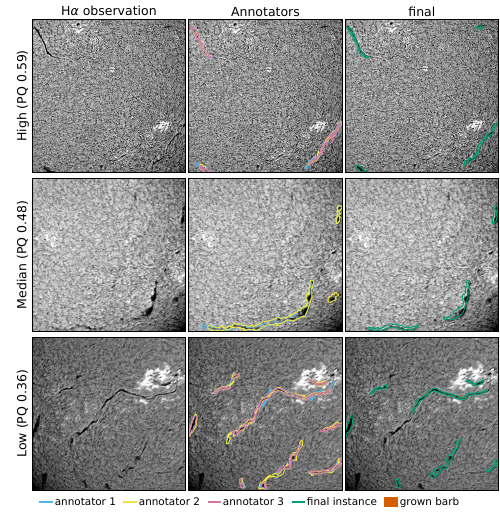}}
        \caption{Held-out observations ($768\times768$ crops) at the 90th, 50th and 10th percentiles of per-observation PQ\@.
        Annotator outlines are the union of each record's filaments.}\label{fig:qualitative}
        \Description{Three rows of 768 by 768 pixel GONG H-alpha crops, taken at the 90th, 50th and 10th percentiles of per-observation Panoptic Quality, comparing the filament outlines drawn by the annotators with the predicted instance masks.
        Agreement is close in the top row, a long filament is split in two in the middle row, and many annotated filaments are missed in the bottom row.}
    \end{figure}

    Figure~\ref{fig:qualitative} shows held-out observations at the 90th, 50th and 10th percentiles of per-observation PQ among the 192 that have at least two records and four filaments per record.
    At the 90th percentile, the instances follow the annotated outlines and one filament is missed across three records.
    At the median, a long filament (about 13{,}800\,px) is predicted in two pieces, and its best IoU of 0.35 counts as a miss.
    At the 10th percentile, the annotators draw 9, 14 and 16 filaments and the model misses 3, 10 and 10.
    The score depends strongly on how many filaments a record includes.
    Barb growth adds 166\,px across the three crops, so the masks hold the filament bodies and just the clearest barbs.

    \subsection{Model Progression}\label{subsec:progression}
    In Table~\ref{tab:progression}, the gain of the Lovász row includes 0.007 from the extra fine-tuning alone.
    The finer grid and the SimMIM-style pretraining fall below the adoption bar on the nested score (+0.0016, +0.0002) but I keep them because they cost nothing at inference.
    The last two rows cost PQ\@.
    The stricter cut follows leaderboard probes, which suggest that the test labels keep fewer faint filaments (0.40 at two strict cuts, 0.37 at a liberal one, 0.36 and 0.37 with fattened and thinned masks).
    Barb growth costs 0.0024 and is kept because the organisers want barbs.
    A ten-model ensemble first reached 0.40 (OOF 0.4507).
    Every later model scored 0.39 or 0.40 on the two-decimal leaderboard, and later steps could only be judged out of fold.

    \begin{table}[t]
        \caption{Steps of \texttt{final}, each row keeping the steps above it.
        Pooled OOF PQ without barbs, except the last row.}\label{tab:progression}
        \footnotesize
        \begin{tabular}{lrrr}
            \toprule
            Step & PQ & Nested & Gain \\
            \midrule
            ResNet34 U-Net++, base stage & 0.4390 & --- & --- \\
            + Lovász fine-tune & 0.4503 & --- & +0.0113 \\
            + MiT-B2 family & 0.4539 & --- & +0.0036 \\
            + HRNet-W32 family & 0.4564 & 0.4548 & +0.0025 \\
            Finer calibration grid & 0.4594 & 0.4564 & +0.0030 \\
            + Crop refiner & 0.4637 & 0.4628 & +0.0043 \\
            + Zoom member & 0.4659 & 0.4653 & +0.0022 \\
            + SimMIM-style pretraining & 0.4664 & 0.4655 & +0.0005 \\
            + D4 TTA, refiner retrained on its maps & 0.4700 & 0.4691 & +0.0036 \\
            Shipped IoU cut 0.32 (OOF best 0.28) & 0.4692 & --- & $-$0.0008 \\
            + Barb growth & 0.4668 & --- & $-$0.0024 \\
            \bottomrule
        \end{tabular}
    \end{table}

% ==================================== %
%           WHAT DID NOT WORK          %
% ==================================== %
\section{What Did Not Work}\label{sec:negative}
    \small
    Table~\ref{tab:negative} lists the rejected changes, each scored after calibration against a matching control.
    None passes the adoption rule of Section~\ref{sec:data}.
    clDice~\cite{shit2021cldice} and differentiable morphology losses were also dropped, and a dedicated barb head gave no PQ gain (best +0.0001) because it extended filament edges instead of adding barbs.

    \begin{table}[t]
        \caption{Rejected changes, as pooled OOF PQ against the matching control.}\label{tab:negative}
        \footnotesize
        \begin{tabular}{lrrr}
            \toprule
            Change & PQ & Control & Gain \\
            \midrule
            CLAHE~\cite{zuiderveld1994clahe} contrast enhancement & 0.4367 & 0.4390 & $-0.0023$ \\
            GONG pseudo-labels & 0.4353 & 0.4390 & $-0.0037$ \\
            Lovász hinge from scratch & 0.4446 & 0.4503 & $-0.0057$ \\
            $1024\times1024$ training crops & 0.4458 & 0.4503 & $-0.0045$ \\
            Ensemble distillation & 0.4465 & 0.4503 & $-0.0038$ \\
            Tversky loss~\cite{salehi2017tversky} in the fine-tune & 0.4585 & 0.4594 & $-0.0009$ \\
            Longer fine-tune & 0.4589 & 0.4594 & $-0.0005$ \\
            Thin-aware fine-tune & 0.4599 & 0.4594 & $+0.0005$ \\
            35 models instead of 15 & 0.4558 & 0.4564 & $-0.0006$ \\
            Magnetogram head, in ensemble & 0.4550 & 0.4549 & $+0.0001$ \\
            Watershed instance splitting & 0.388 & 0.443 & $-0.055$ \\
            YOLO26m-seg~\cite{jocher2026yolo26} member, score-ordered & 0.4521 & 0.4641 & $-0.0120$ \\
            Spine auxiliary head, with refiner & 0.4650 & 0.4637 & $+0.0013$ \\
            Second refiner pass or other encoders, best & 0.4692 & 0.4700 & $-0.0008$ \\
            \bottomrule
        \end{tabular}
    \end{table}

% ==================================== %
%              LIMITATIONS             %
% ==================================== %
\section{Limitations}\label{sec:limitations}
    \small
    All OOF scores and intervals belong to the five-fold system (models on about 80\% of the observations, one refiner per fold).
    The released variants are the same recipe retrained once on all 707 observations, with the final epoch kept and the refiner of fold 0, and with the cuts applied unchanged.
    No labelled data can score them without leakage, so their quality relative to the five-fold system is not measured.
    Keeping the final epoch instead of the validation-selected one changed OOF PQ by $+0.0009$.
    A nested check without fold 0 was not run.

    No test image or label enters any training stage.
    Only the IoU cut of \texttt{final} (0.32 against an OOF best of 0.28) follows leaderboard probes (Section~\ref{subsec:progression}).
    Each configuration is one training run.
    The OOF-to-leaderboard gap of about 0.07 is unexplained, so the OOF figures rank methods and do not forecast the test score.

    \normalsize

% ==================================== %
%              CONCLUSION              %
% ==================================== %
\section{Conclusion}\label{sec:conclusion}
    The \texttt{final} variant reaches an out-of-fold PQ of 0.4668 and 0.40 on the public leaderboard, and the lighter variants give up at most 0.016 PQ for inference up to nine times faster.
    The crop refiner was the largest late gain, and most other changes failed the adoption rule.
    The gap of about 0.07 between out-of-fold and leaderboard PQ remains open.
    Missed filaments (24\% of those annotated) and barbs, where annotators overlap on 40\% of thin pixels, are the most obvious places to look next.

% ==================================== %
%            ACKNOWLEDGMENT            %
% ==================================== %
\section{Acknowledgment}\label{sec:acknowledgment}
    % Do not change
    The organization of the Filament Segmentation Challenge 2026 is partially supported by the U.S. National Science Foundation (NSF) under Grant No. 2209912 and 2433781, directorate for Computer and Information Science and Engineering (CSE), and Office of Advanced Cyberinfrastructure (OAC), and Grant No. 2511630, AST Division Of Astronomical Sciences and MPS Directorate for Mathematical and Physical Sciences.

    The Filament Segmentation Challenge 2026 is sponsored by the U.S. National Science Foundation (NSF) National Solar Observatory (NSO).

    This work utilizes GONG data obtained by the NSO Integrated Synoptic Program, managed by the National Solar Observatory, which is operated by the Association of Universities for Research in Astronomy (AURA), Inc.\ under a cooperative agreement with the National Science Foundation and with contribution from the National Oceanic and Atmospheric Administration. The GONG network of instruments is hosted by the Big Bear Solar Observatory, High Altitude Observatory, Learmonth Solar Observatory, Udaipur Solar Observatory, Instituto de Astrofísica de Canarias, and Cerro Tololo Interamerican Observatory.

\bibliographystyle{ACM-Reference-Format}
\bibliography{main}

\end{document}